\documentclass[letterpaper]{article}
\usepackage{aaai2027}
\nocopyright
\usepackage[hyphens]{url}
\usepackage{graphicx}
\usepackage{natbib}
\usepackage{caption}
\usepackage{booktabs}
\usepackage{multirow}
\usepackage{amsmath}
\usepackage{amssymb}
\usepackage{flafter}
\usepackage{xcolor}
\usepackage{tikz}
\usetikzlibrary{arrows.meta,positioning,fit,calc}
\newcommand{\boldblack}[1]{\textcolor{black}{\bfseries #1}}
\newcommand{\best}[1]{\boldblack{#1}}
\newcommand{\code}[1]{\texttt{#1}}

\ifPDFTeX
\else
\AtBeginDocument{}
\fi
\begin{document}

\title{ChemFlowAgent: Expert-Audited, Skill-Grounded Multi-Agent Generation of Executable IDAES Chemical Process Simulations}
\author{%
    Yuxin Lin\textsuperscript{\rm 1\textdagger},
    Ziyun Zhang\textsuperscript{\rm 2\textdagger},
    Eldin Wee Chuan Lim\textsuperscript{\rm 2\textasteriskcentered},
    Xinghao Ding\textsuperscript{\rm 1\textasteriskcentered}
}
\affiliations{
\textsuperscript{1}Key Laboratory of Multimedia Trusted Perception and Efficient Computing,
Ministry of Education of China, Xiamen University, Xiamen, China
\\
\textsuperscript{2}Department of Chemical \& Biomolecular Engineering,
National University of Singapore
\\
{\small
\{linyx0407@stu.xmu.edu.cn, dxh@xmu.edu.cn\}
\\
\{ziyun\_zhang@u.nus.edu, chelwce@nus.edu.sg\}
}
}
\makeatletter
\g@addto@macro\@thanks{%
    \footnotetext[1]{Corresponding authors.}%
    \footnotetext[2]{These authors contributed equally.}%
}
\makeatother
\maketitle

\begin{abstract}
Constructing reliable chemical-process simulations from natural-language requirements requires coordinated decisions about flowsheet topology, thermodynamic models, degrees of freedom, and numerical initialization. Prior text-to-simulation agents have introduced debugging loops, but systems built around proprietary process simulators primarily repair models through external execution feedback. Because the intended flowsheet and intermediate modeling decisions remain implicit, failures are difficult to attribute systematically to planning, specification, or implementation decisions. We present ChemFlowAgent, a LangGraph-based, inspectable workflow for generating IDAES simulations. A Planner translates each request into a structured, machine-checkable Process Specification that explicitly represents the intended unit-operation and stream topology. An IDAES skill library, developed from executable examples in the official IDAES repository, provides reusable patterns for unit construction and initialization. Stage-specific validators examine execution outcomes, while a validation-routed Debug Agent attributes failures to the plan, Process Specification, or generated code and directs repair to the corresponding artifact. We also introduce ChemFlowBench, a benchmark comprising 340 unique natural-language process-simulation requests written by chemical engineering experts. Under a strict evaluation requiring successful IDAES execution, solver convergence, a non-empty official IDAES unit-model inventory, and a valid visible SVG, ChemFlowAgent solves 296 cases (87.06\%), outperforming mini-SWE-agent by 25.59 percentage points. These results indicate that explicit intermediate representations, validation-guided repair, and reusable simulator knowledge can substantially improve the reliability of automated process-simulation construction.
\end{abstract}

\section{\boldblack{Introduction}}

Process simulation is a shared computational substrate for many manufacturing industries. It lets engineers compare feedstocks, size and connect equipment, evaluate separations and reactions, test operating windows, study safety and environmental trade-offs, and diagnose plant modifications before committing to experiments or production changes~\cite{lee2022idaes,grossmann2005systematic}. Open-source frameworks such as IDAES~\cite{lee2022idaes} make these capabilities programmable, but an executable flowsheet still requires substantial expert labor. The engineer must select a compatible thermodynamic package, instantiate units with the right configuration flags, connect material streams through legal ports, close a square set of specifications, initialize coupled nonlinear units, and solve the resulting model. A syntactically correct script is therefore not enough: one wrong semantic or numerical decision can invalidate the entire simulation.

\begin{figure*}[t]
\centering
\includegraphics[width=0.98\textwidth]{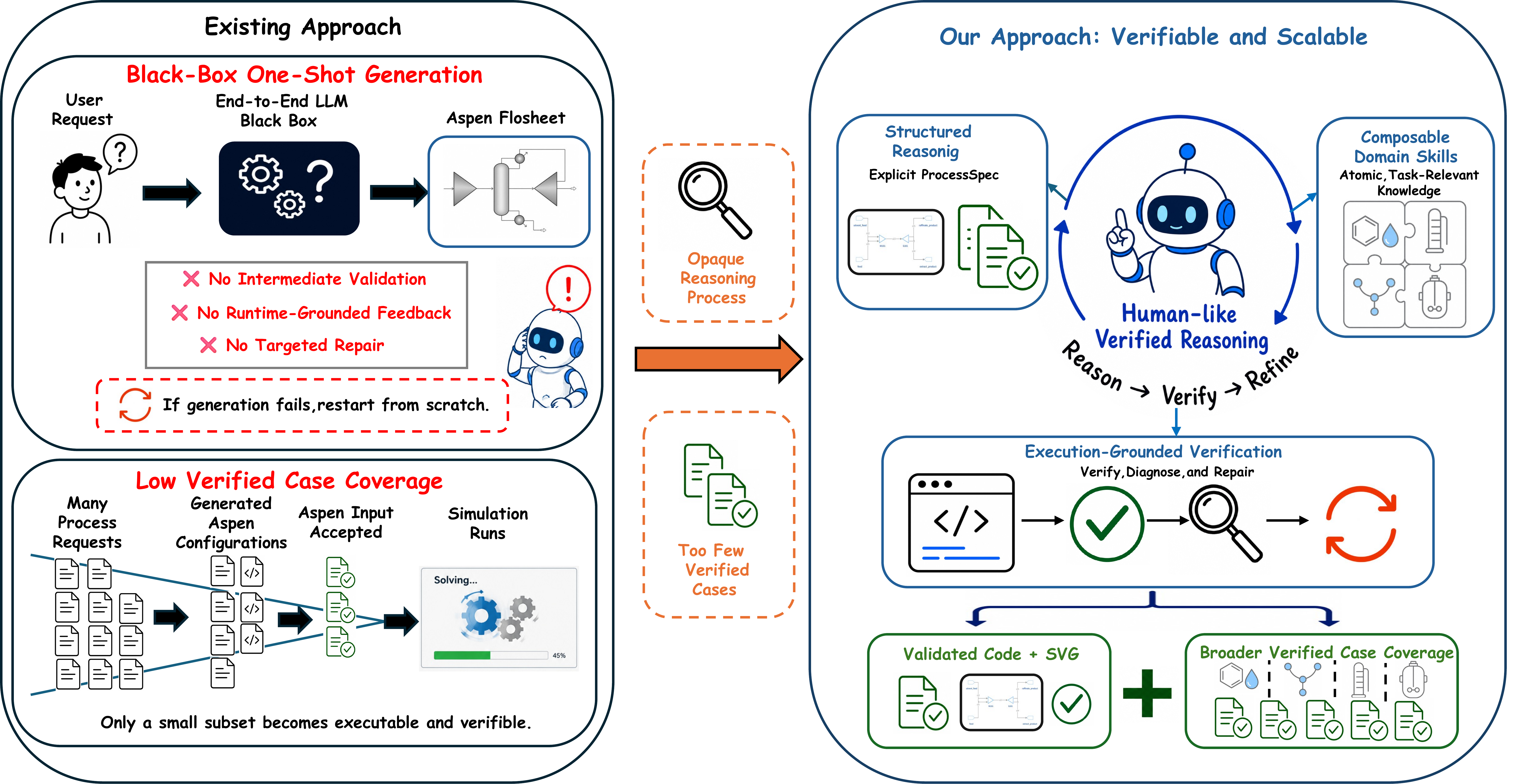}
\caption{Research gap and proposed direction. Existing one-shot systems map a user request directly to a simulator flowsheet without intermediate validation, runtime-grounded feedback, or targeted repair. This opaque pipeline progressively reduces coverage from generated configurations to accepted inputs, completed runs, and verified cases. ChemFlowAgent instead combines an explicit Process Specification, composable domain skills, and execution-grounded verification to support diagnosis and targeted repair, yielding validated code and SVGs over broader request coverage.}
\label{fig:motivation}
\end{figure*}

LLMs suggest an appealing interface: a user describes a process and the system constructs the simulation. Figure~\ref{fig:motivation} summarizes why the prevailing generation pattern remains unreliable. In the upper panel, a request is mapped by an end-to-end LLM directly to an Aspen-style flowsheet. There is no intermediate design record to validate, no runtime-grounded feedback attached to a construction decision, and no targeted repair route; a failed generation is therefore restarted or perturbed as a whole. The lower panel shows the resulting coverage funnel: many process requests may yield candidate Aspen configurations, fewer are accepted as simulator inputs, fewer still complete a simulation run, and only a small subset becomes executable and verifiable. Because the reasoning between these checkpoints is opaque, changing temperatures, pressures, initialization order, or prompts cannot establish why the original artifact failed.

A human process engineer works differently. The engineer externalizes the intended topology, checks units, streams, operating specifications, property packages, ports, and degrees of freedom, inspects the first failed execution checkpoint, and changes the smallest responsible part. The right side of Figure~\ref{fig:motivation} translates this practice into three system requirements: structured reasoning through an explicit Process Specification, composable task-relevant domain skills, and execution-grounded verification that cycles through verification, diagnosis, and repair. Their combination is intended to replace the narrowing black-box funnel with validated code and SVG outputs across a broader set of user requests. This self-audit capability is the missing organizing principle for reliable agentic process construction.

Two forms of engineering knowledge are needed to reproduce this behavior. First, the system needs an explicit record of what it intended to build so that a failure can be attributed to a stage rather than hidden inside a long prompt. Second, it needs concrete simulator experience. IDAES programs are sensitive to small implementation conventions: a Mixer may require named inlets, a state block may be time-indexed, a Product unit may need initialization after state propagation, and a recycle loop may require tear-stream initialization before the final solve. Generic agents usually rely on latent model memory or copy whole demonstrations; neither gives a controlled, reusable memory of these line-level practices. ChemFlowAgent addresses both gaps with a Process Specification contract, a local skill library distilled from executable examples, and a Debug Agent that routes structured failure evidence to the responsible stage.

We propose ChemFlowAgent, a multi-agent framework for expert-audited, skill-grounded IDAES case synthesis from natural language. The workflow is implemented as a LangGraph state graph with a typed shared state and validation-driven conditional edges. A Planner converts a user request into an auditable process paragraph; a deterministic Process Specification node normalizes units, arcs, specifications, initialization, and solve directives; and a local lookup module retrieves reusable simulator skills. A Code Agent synthesizes the Python/IDAES module under these contracts. Preflight, static-audit, and runtime checks produce structured evidence, and a Debug Agent classifies the earliest responsible stage before routing a targeted repair. The system therefore follows the same basic loop as a human expert: state an intended design, inspect each boundary, isolate the first violation, and revise only the affected artifact.

We evaluate ChemFlowAgent on ChemFlowBench, a 340-request benchmark spanning diverse process categories and request lengths after exact-request deduplication. The system achieves 296 strict end-to-end successes (87.06\%) and substantially outperforms both mini-SWE-agent and six aligned process-generation baselines. Ablations show that both skill entries and the deterministic workflow are necessary: removing skill entry lookup lowers SCR to 77.65\%, while keeping only the Planner, Code, and Debug agents lowers SCR to 59.41\%.

Our contributions are:
\begin{itemize}
\item We formulate natural-language process simulation generation as \textit{generalizable executable case synthesis}, emphasizing broad coverage of user-oriented requirements rather than demonstration-level generation on a few curated flowsheets.
\item We introduce Process Specification, a structured intermediate representation that grounds LLM planning decisions in explicit units, arcs, operating specifications, initialization, and solve directives.
\item We introduce a validation-driven Debug Agent that localizes the earliest failed construction stage and routes repair to the responsible artifact, making agent behavior closer to expert self-audit than blind parameter search.
\item We develop an IDAES skill library from executable examples in the official IDAES repository and use local retrieval to provide the code-generation agent with reusable patterns for unit construction and initialization.
\item We introduce ChemFlowBench, a literature- and simulator-grounded benchmark of 340 unique natural-language process requests, and conduct a controlled comparison against mini-SWE-agent, six aligned process-generation methods, two component ablations, and two retry-feedback ablations under one strict executable-code-and-SVG protocol.
\end{itemize}

\section{\boldblack{Related Work}}

\subsection{\boldblack{AI-Generated Chemical Process Flowsheets}}

Recent work has connected LLM agents with process-engineering artifacts, including text-to-simulation workflows~\cite{tian2026textsimulation}, sketch-to-HYSYS generation~\cite{bahamdan2026sketch2simulation}, process-development cohorts~\cite{ceproagents2026}, simulator-control agents~\cite{llmprocessagent2026}, context-grounded industrial flowsheet modeling~\cite{schaefer2026context}, text-to-flowsheet digitization~\cite{texttoflowsheet2026}, P\&ID generation~\cite{srinivas2025autochemschematic}, process-engineering LLM operating systems~\cite{srinivas2024llmos}, and multi-agent process optimization~\cite{llmguidedoptimization2025}. These studies establish that LLMs can assist topology extraction, conceptual design, simulator scripting, and interactive model manipulation. The unresolved issue is diagnostic accountability across the coverage funnel in Figure~\ref{fig:motivation}: simulator input acceptance, successful execution, and verifiable output are distinct checkpoints, yet a failed case is often reduced to a final error or another parameter trial. Without an inspectable intermediate design, the system cannot expose the first invalid engineering decision or route evidence to the component that made it. ChemFlowAgent studies the complementary setting of broad natural-language-to-IDAES synthesis and makes stage-level audit and repair the central design objective.

The closest evaluation precedent is Tian et al.'s \textit{From Text to Simulation}, whose score combines economic feasibility, environmental sustainability, process safety, technical feasibility, and topological rationality~\cite{tian2026textsimulation}. We adopt this scoring idea, but our generation target is an executable IDAES module with a validated SVG and an inspectable repair trace. Sketch2Simulation and CeProAgents provide relevant multi-agent baselines through domain-specific task decomposition~\cite{bahamdan2026sketch2simulation,ceproagents2026}. However, their direct generation evaluations remain limited in scale: Sketch2Simulation covers four case studies, whereas the text-to-flowsheet generation component of CeProAgents covers 30 cases~\cite{bahamdan2026sketch2simulation,ceproagents2026}. Moreover, role separation alone does not provide the two capabilities of a human expert: identifying which intermediate artifact first became inconsistent and reusing concrete simulator implementation experience. We therefore evaluate these baselines under the same text-to-IDAES interface and strict execution contract, enabling comparison under a common protocol.

\subsection{\boldblack{Multi-Agent Collaborative Workflows}}

General-purpose multi-agent and software-engineering agents decompose tasks into roles, tool use, execution, and repair loops~\cite{hong2023metagpt,qian2023communicative,codeact2024,openhands2024,agentless2024,minisweagent2025,confuciuscodeagent2025}. Execution-based code benchmarks such as HumanEval, MBPP, CodeContests, and SWE-bench likewise emphasize that generated programs must run, not merely look plausible~\cite{chen2021evaluating,austin2021program,li2022competition,jimenez2024swe}. These systems motivate our use of execution feedback, but they do not encode the simulator-specific audit trail needed for chemical engineering. A valid IDAES case must choose compatible property packages, connect legal ports, close degrees of freedom, initialize nonlinear units, and converge numerically; a generic retry loop can observe failure without knowing which of these contracts was violated. ChemFlowAgent combines multi-agent generation with ProcessSpec normalization, a line-level IDAES skill library, and deterministic validation gates. Traditional process-synthesis work based on optimization superstructures, rule-based heuristics, or learned design models also informs this contract-driven view~\cite{grossmann2005systematic,achenie1990algorithmic,schweidtmann2022graph,ji2023automated}, but those methods usually assume predefined design spaces rather than compact natural-language intents.

\section{\boldblack{Problem Formulation}}

Let $q$ denote a natural-language process request specifying a manufacturing objective, such as feedstock, desired transformation or separation, operating constraints, and reporting requirements. The workflow returns a status, executable IDAES code, official visualization, audit trace, and failure stage:
\[
F(q) \to (s, c, v, a, m),
\]
where $s \in \{\text{success}, \text{failure}\}$, $c$ is the generated Python module, $v$ is the serialized flowsheet visualization, $a$ contains the planning paragraph, ProcessSpec JSON, retrieved skills, validation logs, and debug traces, and $m$ identifies the earliest unresolved failure stage when $s=\text{failure}$. This stage label distinguishes planning, topology, API, and numerical failures that a generic convergence flag cannot explain.

A case succeeds if and only if it passes all stages:
\begin{enumerate}
\item \boldblack{Code Generation:} Valid Python syntax is produced.
\item \boldblack{Preflight Construction:} The flowsheet, unit operations, arcs, and property packages are instantiated without exceptions.
\item \boldblack{Static Audit:} Degrees of freedom, port connectivity, and property-package consistency checks pass.
\item \boldblack{Runtime Execution:} Initialization and solver invocation converge to a valid numerical solution.
\item \boldblack{Official Visualization:} The IDAES serializer reports a non-empty unit inventory and produces a visible SVG flowsheet.
\end{enumerate}

This formulation differs from traditional code-generation benchmarks by requiring not just syntactic or type correctness, but successful interaction with an external simulation framework, numerical convergence, an official flowsheet visualization, and an inspectable explanation of where repair should begin.

\section{\boldblack{Method}}

\subsection{\boldblack{Overview}}

\begin{figure*}[t]
\centering
\includegraphics[width=0.99\textwidth]{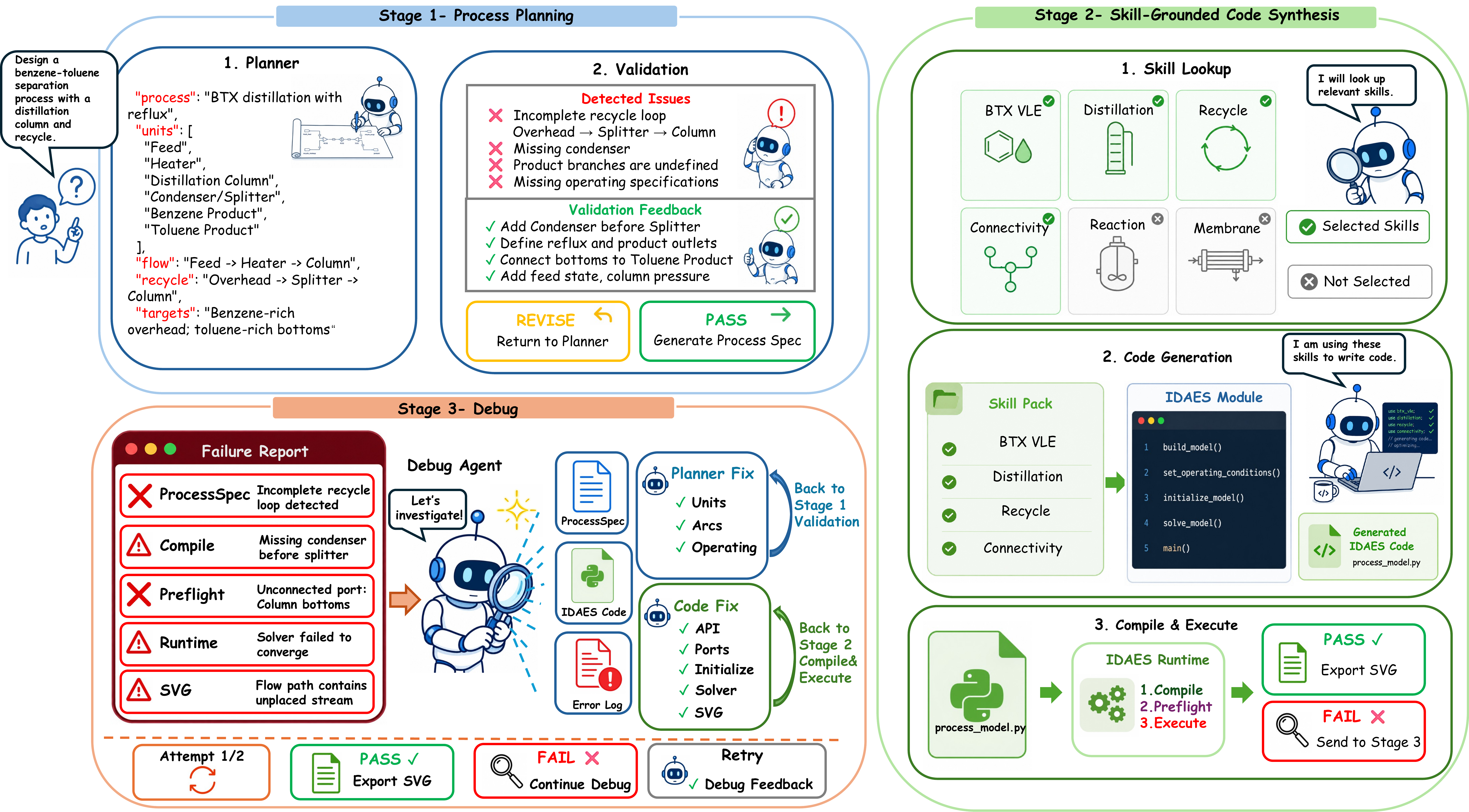}
\caption{ChemFlowAgent's three-stage workflow, illustrated with a benzene--toluene distillation and recycle request. Stage~1 validates and revises an explicit process plan before producing Process Specification. Stage~2 selects task-relevant IDAES skills, generates the module, and checks compilation, preflight construction, execution, and SVG export. Stage~3 combines Process Specification, code, and error evidence to choose a planner-side or code-side fix and returns only to the responsible checkpoint.}
\label{fig:architecture}
\end{figure*}

Figure~\ref{fig:architecture} presents ChemFlowAgent as a three-stage, evidence-carrying workflow. Stage~1, process planning, converts the request into an explicit process plan and validates it before code generation. In the illustrated benzene--toluene case, the validator can identify an incomplete recycle loop, a missing condenser, undefined product branches, and absent operating specifications; the revised plan is accepted only after these defects are resolved and then becomes Process Specification. Stage~2, IDAES code generation, retrieves only task-relevant skills, constructs a complete module, and subjects it to compilation, preflight, execution, and official SVG export. Stage~3, targeted debugging, receives a structured failure report together with Process Specification, generated code, and the error log. It separates planner-side defects in units, arcs, or operating specifications from code-side defects in APIs, ports, initialization, solver use, or SVG export, and routes the repair back to the corresponding checkpoint.

The implementation preserves this three-stage logic in a LangGraph state graph. Planner, Code, and Debug agents handle open-ended language and repair reasoning, whereas Process Specification normalization, local skill lookup, context construction, and validation are deterministic simulator-facing transformations. The shared state stores the request, process plan, Process Specification, retrieved skills, generated code, validation logs, and debug feedback, so the reason for each back edge is inspectable. A bounded retry budget makes the number of repair attempts controlled and comparable across cases.

\subsection{\boldblack{Intent-to-Specification Translation}}

This module corresponds to the Stage~1 Planner Agent, Planner Validator, and Process Specification node in Figure~\ref{fig:architecture}. The Planner Agent converts the natural-language request into a structured process paragraph describing the process family, property package, required entries, units, arcs, operating specifications, initialization, and solve procedure. This checkpoint externalizes the intended process before implementation. For the benzene--toluene example, it explicitly identifies the feed, heater, column, condenser or splitter, product streams, reflux connection, and operating targets rather than passing the request directly to code generation.
A deterministic Planner Validator checks that the required sections are present, units and arcs are parseable, topology is consistent, operating specifications use supported forms, and distinct feed sources are preserved. In Figure~\ref{fig:architecture}, it detects an incomplete recycle loop, a missing condenser, undefined product branches, and absent operating specifications. The plan must address these defects before proceeding, making planning failures observable before they become entangled with code or solver errors.
The Process Specification node then parses the validated paragraph into a JSON intermediate representation containing explicit units, arcs, operating specifications, initialization, solve, and report fields. As a rule-based transformation rather than an LLM agent, it normalizes topology and semantics by inserting required mixers, standardizing entry aliases, removing invalid or orphaned elements, repairing configuration flags, resolving dependent specifications, and integrating column-related structures. The resulting Process Specification serves as the authoritative input to downstream code generation.

\subsection{\boldblack{Line-Level IDAES Skill Library Construction}}

This module constructs the local IDAES skill library used by ChemFlowAgent from complete executable examples in the official IDAES repository. Instead of storing whole flowsheets, it extracts reusable line-level patterns for unit construction, port usage, topology, operating specifications, initialization, and solver routines. For example, mixer skills record named-inlet conventions, heater skills capture heat-duty and state-propagation patterns, reactor skills describe conversion or stoichiometry settings, and recycle skills capture tear-stream initialization. Each entry records its purpose, applicable IDAES or Pyomo objects, usage conditions, variable conventions, and common failure modes. These details address implementation errors that generic prompts often miss, such as time indexing, named Mixer inlets, Product initialization, and independent split-fraction specifications.
The entries are organized by process family, unit operation, topology, property-package usage, initialization method, and solver routine. Representative families include feed and product ports, mixer with named inlets, flash separator, heater, stoichiometric reactor, recycle loop topology, sequential decomposition recycle initialization, and solve with IPOPT. The resulting library provides compact, locally retrievable simulator experience without copying complete cases, whereas generic agents must rely on latent model knowledge or examples supplied in the prompt.

\subsection{\boldblack{Skill-Grounded Code Synthesis}}

This module corresponds to Stage~2 online Skill Lookup, Code Context Builder, and Code Agent execution. Given a normalized Process Specification, local lookup maps aliases such as feed, mixer, flash, column, and recycle to standard skill IDs, removes unknown entries, and filters skills incompatible with the current process. For the illustrated case, BTX vapor--liquid equilibrium, distillation, recycle, and connectivity skills are retained, while unrelated reaction and membrane skills are rejected. The context builder combines the Process Specification, retrieved skills, validation reports, runtime rules, and debug feedback into a structured JSON context and constraint file. The Process Specification remains authoritative, only retrieved skills may be referenced, complete examples may not be copied, and IDAES-specific indexing and initialization rules must be followed.
The Code Agent uses this context to generate a complete Python/IDAES module. It creates the flowsheet and required units, connects valid ports, applies operating specifications, initializes and solves the model, and reports selected quantities. Unlike direct text-to-code generation, its structural decisions are constrained by the Process Specification, while retrieved skills provide simulator-specific implementation patterns. The agent therefore reuses concrete knowledge of Mixer, Flash, and recycle-loop construction without copying a complete prior case.

\subsection{\boldblack{Validation-Driven Repair Loop}}

This module corresponds to the Stage~2 validation stack and Stage~3 Debug Agent in Figure~\ref{fig:architecture}. It imitates how a human process engineer audits a simulation: inspect the intended design, examine the executable model in a fixed order, stop at the first violated checkpoint, and repair the smallest responsible artifact. The generated module undergoes four ordered checks:
\begin{itemize}
\item \textit{Compilation:} Check Python syntax, imports, and module formation before simulator construction.
\item \textit{Preflight:} Construct the flowsheet and audit unit creation, arc and port connectivity, property assignments, and degrees of freedom.
\item \textit{Runtime Execution:} Run initialization and the solve sequence; success requires an optimal solver termination.
\item \textit{Official Visualization:} Verify a non-empty IDAES unit-model inventory and export a non-empty, visible SVG.
\end{itemize}
Each stage records the first failed check, the affected artifact, and the simulator error. As in an expert review, this evidence is preserved with the corresponding engineering decision rather than reduced to a single ``not converged'' signal.
When a check fails, the Debug Agent acts as an expert reviewer by jointly examining the Process Specification, generated IDAES code, error log, and retrieved context. It determines whether the earliest responsible decision belongs to the process design or its implementation and produces a structured audit report. A planner-side repair revises units, arcs, or operating specifications and returns through Stage~1 validation and Process Specification normalization. A code-side repair revises API usage, ports, initialization, solver handling, or SVG export and returns to Stage~2 compilation and execution. The conditional LangGraph edge implements this decision, while the shared state preserves its supporting evidence. Only the responsible artifact is revised and then re-audited through the relevant checkpoints. This workflow mirrors human expert practice: make the intended design explicit, inspect each boundary, localize the first inconsistency, and correct the decision that caused it.

\section{\boldblack{Experiments}}

\begin{table*}[!t]
\centering
\normalsize
\setlength{\tabcolsep}{2pt}
\renewcommand{\arraystretch}{1.12}
\begin{tabular*}{\textwidth}{@{}l@{\extracolsep{\fill}}rrrrrrrr@{}}
\toprule
\multirow{2}{*}{\boldblack{Method}} &
\multirow{2}{*}{\boldblack{Succ.}} &
\multicolumn{3}{c}{\boldblack{SCR (\%)}} &
\multicolumn{4}{c}{\boldblack{Failure-penalized judge score}} \\
\cmidrule(lr){3-5}
\cmidrule(lr){6-9}
& &
\multicolumn{1}{c}{\boldblack{All}} &
\multicolumn{1}{c}{\boldblack{Skill-src. (61)}} &
\multicolumn{1}{c}{\boldblack{No trace (279)}} &
\multicolumn{1}{c}{\boldblack{GPT}} &
\multicolumn{1}{c}{\boldblack{Claude}} &
\multicolumn{1}{c}{\boldblack{Gemini}} &
\multicolumn{1}{c}{\boldblack{Mean}} \\
\midrule
mini-SWE-agent
& 209
& 61.47
& 54.10
& 63.08
& 0.5186
& 0.5919
& 0.6372
& 0.5826 \\

CeProAgent
& 73
& 21.47
& 29.51
& 19.71
& 0.3453
& 0.3659
& 0.3755
& 0.3622 \\

CAMEL
& 60
& 17.65
& 22.95
& 16.49
& 0.3221
& 0.3407
& 0.3460
& 0.3363 \\

Generic Multi-Agent
& 59
& 17.35
& 21.31
& 16.49
& 0.3192
& 0.3382
& 0.3442
& 0.3339 \\

Phoenix
& 53
& 15.59
& 22.95
& 13.98
& 0.3002
& 0.3225
& 0.3223
& 0.3150 \\

Sketch2Simulation
& 54
& 15.88
& 19.67
& 15.05
& 0.3096
& 0.3308
& 0.3331
& 0.3245 \\

RTADev
& 53
& 15.59
& 19.67
& 14.70
& 0.3068
& 0.3289
& 0.3317
& 0.3225 \\

\midrule

\boldblack{Ours: ChemFlowAgent}
& \best{296}
& \best{87.06}
& \best{90.16}
& \best{86.38}
& \best{0.7741}
& \best{0.8131}
& \best{0.8341}
& \best{0.8071} \\

\bottomrule
\end{tabular*}
\caption{Main comparison on the complete 340-request ChemFlowBench. Successes and overall SCR use all requests; Skill-src. and No trace report SCR on the 61/279 provenance split. Failure-penalized judge scores are also evaluated on all 340 requests and are reported on a 0--1 scale; failed cases receive a penalty factor of 0.3, and Mean averages GPT-5.4, Claude 4.6 Opus, and Gemini 3.1 Pro.}
\label{tab:main_comparison}
\end{table*}

\subsection{\boldblack{Benchmark Construction}}

We introduce \boldblack{ChemFlowBench}, a benchmark designed to reflect how manufacturing users request chemical-process simulations. Chemical-process experts collect human-written requirements grounded in chemical-engineering literature and public simulator examples~\cite{grossmann2005systematic,achenie1990algorithmic,schweidtmann2022graph,ji2023automated,tian2026textsimulation,texttoflowsheet2026}, covering separations, reactions, recycle networks, heat integration, pressure-changing operations, water treatment, and open-property cases. Experts convert each source into a self-contained user request specifying the feed, intended transformation or separation, operating constraints, and expected products. All requests are checked for chemical coherence, simulator relevance, and traceable provenance without exposing reference code or target flowsheets.
ChemFlowBench contains 340 unique requests after exact-request deduplication, including 203 long, 90 medium, and 47 short requests. To evaluate generalization beyond the knowledge represented in the skill library, we construct the benchmark with 61 requests related to skill-library sources and 279 requests unrelated to those sources. Every method receives only the request text, so the benchmark measures request-to-simulation synthesis rather than reconstruction from reference artifacts.

\subsection{\boldblack{Baselines and Protocol}}

We compare ChemFlowAgent with mini-SWE-agent~\cite{minisweagent2025}, a compact execution-and-repair software-engineering agent, and six aligned process-generation methods: Generic Multi-Agent, RTADev, CAMEL, CeProAgent~\cite{ceproagents2026}, Sketch2Simulation~\cite{bahamdan2026sketch2simulation}, and Phoenix. The six methods are prompt-level adaptations of their role decomposition or workflow logic to the same text-to-IDAES interface and share the same runner and strict evaluator. This controls the backend and execution environment while testing whether a method can construct, inspect, and repair a process rather than merely produce a plausible first script. ChemFlowAgent uses the complete Process Specification, skill-entry lookup, validation, and routed-debug workflow described above.

All methods use GPT-5.4 and are evaluated on the same 340 requests in the same Python/IDAES environment. A strict success requires a standalone generated module, successful syntax, import, and build checks, completion of \code{main()}, a successful model lifecycle, a non-empty official IDAES unit-model inventory, and a valid visible SVG. We report the resulting simulation convergence rate (SCR).

We additionally adopt the five design dimensions of \textit{From Text to Simulation}~\cite{tian2026textsimulation}: economic feasibility ($\mathcal{E}_f$), environmental sustainability ($\mathcal{E}_s$), process safety ($\mathcal{P}_s$), technical feasibility ($\mathcal{T}_f$), and topological rationality ($\mathcal{T}_r$). GPT-5.4, Claude 4.6 Opus, and Gemini 3.1 Pro independently judge each case from the original request, generated process overview, and flowsheet; when code generation fails, only the process overview is available. We use a common design-oriented rubric and compute
\[
S_{\mathrm{raw}}=0.35\mathcal{E}_f+0.25\mathcal{E}_s+0.15\mathcal{P}_s+0.15\mathcal{T}_f+0.10\mathcal{T}_r.
\]
To prevent plausible descriptions from masking non-executable outputs, failed cases receive a penalty factor of 0.3, such that $S_{\mathrm{final}}=0.3S_{\mathrm{raw}}$, while successful cases retain $S_{\mathrm{final}}=S_{\mathrm{raw}}$. All three judges evaluate the eight methods on all 340 requests. We report both SCR and failure-penalized judge scores on the complete benchmark. We also report SCR separately for 61 requests related to skill-library sources and 279 requests unrelated to those sources to evaluate generalization beyond the knowledge represented in the skill library.

\subsection{\boldblack{Main Results}}

Table~\ref{tab:main_comparison} reports the horizontal comparison. ChemFlowAgent succeeds on 296 of 340 requests, reaching 87.06\% SCR. mini-SWE-agent is the strongest non-ablated baseline at 61.47\%, leaving a 25.59-point gap. Among the six process-generation methods, CeProAgent is strongest at 21.47\%, 65.59 points below ChemFlowAgent. The remaining methods cluster between 15.59\% and 17.65\%. The table also separates skill-source-related and no-detected-trace requests for every method. ChemFlowAgent succeeds on 55 of 61 skill-source-related requests (90.16\%) and 241 of 279 no-detected-trace requests (86.38\%), remaining strongest in both groups. This gap is consistent with the narrative motivation: generic execution feedback can tell an agent that a script failed, and role decomposition can distribute work, but neither mechanism by itself records the intended intermediate design or supplies the accumulated simulator experience needed to repair the first violated contract.

\boldblack{Design quality and execution agree.} On the complete 340-request benchmark, ChemFlowAgent obtains failure-penalized scores of 0.7741, 0.8131, and 0.8341 from GPT-5.4, Claude 4.6 Opus, and Gemini 3.1 Pro, respectively, for a three-judge mean of 0.8071. The corresponding mean is 0.5826 for mini-SWE-agent and 0.3622 for CeProAgent. The agreement across judges shows that the observed advantage is not specific to one evaluator.

\boldblack{Residual failures.} Forty-four ChemFlowAgent cases fail the strict protocol after exact-request deduplication. The retained failure stages include incomplete code generation, dictionary or property claims, preflight and static-audit violations, runtime failures, and visualization defects. Because the pipeline retains the first failed stage, these cases are actionable engineering evidence rather than anonymous non-convergences.

\subsection{\boldblack{Ablation Study}}
\boldblack{Component Contributions.} We first isolate the effects of skill entry lookup and deterministic workflow components under the same 340-request protocol. Removing skill entry lookup reduces SCR by 9.41 points and the three-judge mean by 0.0631. Keeping only the Planner Agent (Agent A), Coding Agent (Agent B), and Debug Agent---the three LLM-based components responsible for process planning, code generation, and failure repair---causes a larger 27.65-point SCR reduction and lowers the mean by 0.1702. Table~\ref{tab:component_ablation} reports the execution metrics and aggregate judge score.

\begin{table}[t]
\centering
\normalsize
\setlength{\tabcolsep}{2pt}
\renewcommand{\arraystretch}{1.08}
\begin{tabular}{@{}lrrr@{}}
\toprule
\multicolumn{4}{c}{\boldblack{Execution and aggregate score}} \\
\cmidrule(lr){1-4}
\boldblack{Variant} & \boldblack{Succ.} & \boldblack{SCR (\%)} & \boldblack{Mean} \\
\midrule
\boldblack{Ours: ChemFlowAgent} & \best{296} & \best{87.06} & \best{0.8071} \\
w/o skill entry & 264 & 77.65 & 0.7440 \\
A+B+Debug only & 202 & 59.41 & 0.6369 \\
\bottomrule
\end{tabular}
\caption{Component ablations on 340 requests. Mean is the three-judge failure-penalized score; the minimal-agent variant retains only Planner, Code, and Debug.}
\label{tab:component_ablation}
\end{table}

\subsubsection{\boldblack{Debug-Budget Analysis}}

We next vary the maximum routed-debug budget using the recorded per-attempt validation traces. Allowing one debug round recovers 155 additional cases and raises SCR from 32.65\% to 78.24\%, while increasing average time from 89.2s to 148.3s. A second round recovers another 30 cases, reaching the final 87.06\% SCR at 167.7s per request. The diminishing gain motivates a two-round cap. Table~\ref{tab:debug_budget_ablation} summarizes the resulting accuracy--cost trade-off.

\begin{table}[t]
\centering
\normalsize
\setlength{\tabcolsep}{3pt}
\renewcommand{\arraystretch}{1.08}
\begin{tabular*}{\columnwidth}{@{\extracolsep{\fill}}lrrr@{}}
\toprule
\boldblack{Max. debug rounds} & \boldblack{Succ.} & \boldblack{SCR (\%)} & \boldblack{Avg. time (s)} \\
\midrule
0 & 111 & 32.65 & \best{89.2} \\
1 & 266 & 78.24 & 148.3 \\
\boldblack{2 (Ours)} & \best{296} & \best{87.06} & 167.7 \\
\bottomrule
\end{tabular*}
\caption{Debug-budget ablation on 340 requests. Success is counted at the first strict pass within the budget; time is seconds per request.}
\label{tab:debug_budget_ablation}
\end{table}

\subsubsection{\boldblack{Debug-Feedback Analysis}}

Finally, we separate the effect of additional sampling from the effect of structured failure feedback. The initial generation succeeds on 111 of 340 requests (32.65\%). Blind retry raises SCR to 75.88\% with a mean score of 0.7433, while raw-feedback retry reaches 73.82\% with a mean of 0.7222. Validation-routed debugging reaches 87.06\% and a mean of 0.8071, exceeding blind and raw-feedback retry by 11.18 and 13.24 SCR points and by 0.0638 and 0.0849 mean-score points, respectively. Table~\ref{tab:debug_feedback_ablation} reports this comparison immediately after the analysis.

\begin{table}[!htbp]
\centering
\normalsize
\setlength{\tabcolsep}{3pt}
\renewcommand{\arraystretch}{1.08}
\begin{tabular}{@{}lrrr@{}}
\toprule
\boldblack{Debug setting} & \boldblack{Succ.} & \boldblack{SCR (\%)} & \boldblack{Mean} \\
\midrule
Debug$=0$ & 111 & 32.65 & \multicolumn{1}{c}{--} \\
Blind retry & 258 & 75.88 & 0.7433 \\
Raw-feedback retry & 251 & 73.82 & 0.7222 \\
\boldblack{Ours: routed debug} & \best{296} & \best{87.06} & \best{0.8071} \\
\bottomrule
\end{tabular}
\caption{Debug-feedback ablation on 340 requests. Mean is the three-judge failure-penalized score; the Debug$=0$ row has no meaningful repair score and uses --.}
\label{tab:debug_feedback_ablation}
\end{table}
\section{\boldblack{Conclusion}}

In this paper, we presented ChemFlowAgent, an inspectable workflow for translating natural-language manufacturing requirements into executable chemical-process simulations. The framework decomposes process construction into explicit planning, deterministic Process Specification normalization, skill-guided code generation, staged validation, and targeted repair. By preserving intermediate artifacts and associating execution evidence with the responsible construction stage, ChemFlowAgent follows the audit process of a human engineer rather than treating simulation generation as an opaque sequence of retries. We also introduced ChemFlowBench, a deduplicated 340-request benchmark, to support systematic evaluation across diverse process categories, request lengths, and skill-source relationships. The results show that reliable text-to-simulation generation benefits from explicit intermediate representations, reusable simulator knowledge, and repair decisions grounded in the first violated validation contract. Together, the workflow and benchmark provide a practical foundation for developing process-simulation agents whose decisions can be inspected, diagnosed, and revised. Future work will broaden independently authored industrial requirements, extend the skill library to additional process families, add human expert calibration for design-quality judging, and incorporate adaptive initialization, solver selection, and human-in-the-loop review.

\bibliography{chemflow_agent}

\end{document}